\documentclass[runningheads]{llncs}
\usepackage[T1]{fontenc}
\usepackage{newtxtext}       %
\usepackage[varvw]{newtxmath}       

\usepackage{hyperref}
\usepackage{comment}
\usepackage{booktabs}
\usepackage{multirow}
\usepackage{xspace}
\usepackage{orcidlink}
\usepackage{graphicx}
\usepackage{color}

\newcommand{\ouralgo}{\texttt{HiModSHAP}}

\newcommand{\Mset}{\{m\}_{m=1}^{M}}           
\newcommand{\F}{\mathbb{F}}                   
\newcommand{\Fm}[1]{\F_{#1}}                  
\newcommand{\X}{\mathcal{X}}
\newcommand{\touch}{\tau}                     

\begin{document}
\title{\ouralgo: Hierarchical Multimodal SHAP for Exact Cross-Modal Interactions of Any Order}
\titlerunning{\ouralgo: Hierarchical Multimodal SHAP}
\author{Korbinian Randl\inst{1,*}\orcidlink{0000-0002-7938-2747} \and Franco Rugolon\inst{1,*}\orcidlink{0000-0002-7693-0576}}
\authorrunning{K. Randl \and F. Rugolon}
\institute{1 Department of Computer and Systems Sciences, Stockholm University, Stockholm, Sweden\\
\email{\{korbinian.randl, franco.rugolon\}@dsv.su.se}\\
$^*$ These authors contributed equally to this work.}

\maketitle              
\begin{abstract}
Existing scores that quantify how much a multimodal model relies on cross-modal interactions return a single number, and most stop at pairs of modalities.
With three or more modalities, a pairwise score is not the share of any exact decomposition, and one number does not show which modalities interact, at which order, or through which features.
We present \ouralgo{} (Hierarchical Multimodal SHAP), a model-agnostic framework that decomposes each prediction exactly into own effects and interaction terms of every order, explains any chosen term at feature level with attributions that sum exactly to it, and summarises the terms in interaction shares.
To our knowledge, \ouralgo{} is the first method to compute modality and feature-level interactions at the same time.
We show that InterSHAP, the current state of the art, is a lossy summary of the above  decomposition: it is exact only when no interactions among three or more modalities are present. On synthetic data with exact ground truth, \ouralgo{} recovers the true interaction share of 1.000 for a pure five-modality interaction, whereas InterSHAP yields only 0.625. Moreover, all of \ouralgo{}'s feature-level explanations match the ground truth up to numerical precision.
On two clinical tasks, intensive care mortality and breast cancer metastasis prediction, models with similar interaction shares differ at the feature level. For half of the breast cancer patients, more than 10\% of the interaction involves three or more modalities. This highlights the need for metrics like \ouralgo{} that go beyond pairwise interactions.
\end{abstract}

\section{Introduction}
\label{sec:intro}

Clinical prediction increasingly combines several modalities in one model: intensive care mortality models fuse static patient characteristics with clinical notes or physiological time series~\cite{mondrejevski2024masicu,shashikumar2025composerllm}, and cancer prediction models combine medical images, diagnoses, medications, laboratory tests, and clinical notes~\cite{rugolon2026multimodal,xiang2025cancer}.
Whether a trained model actually draws on evidence that no single modality provides alone is a question about the model rather than the data, and a prerequisite for trusting, debugging, and comparing multimodal models.

Game-theoretic scores answer this question by treating modalities as players of a cooperative game: they quantify \emph{cross-modal interactions}, the part of the output that arises only when modalities are present together, as a share of the model's behaviour, without labels and independently of performance.
InterSHAP~\cite{wenderoth2025measuring}, in particular, is based on the Shapley interaction index~\cite{grabisch1999axiomatic}, but its extension to more than two modalities remains pairwise.
This is a limitation in the settings that motivate multimodal models, where integrating all the available modalities is the main goal.
Consider a metastasis prediction model that raises its risk estimate only when a note describes a suspicious lesion, a tumour marker is elevated, \emph{and} a relevant diagnosis code is recorded: its behaviour is one interaction among three modalities, which a pairwise score spreads over three pairs while assigning each modality a negative own effect that the model does not have (Section~\ref{sec:level1}).
With three or more modalities, a pairwise share can both under- and overestimate the interactions a model uses.
In addition, one number does not show \emph{which} modalities interact, at which order, or through which features, and feature-level methods that explain patch-token pairs in one flat game~\cite{wang2025multishap} or aggregate token attributions per modality~\cite{parcalabescu2023mmshap} do not separate what modalities contribute alone from what they contribute together.

We address these gaps with \ouralgo{} (Hierarchical Multimodal SHAP)\footnote{Code: \url{https://github.com/FoxtrotRomeo/multimodal_SHAP}.}, a post-hoc, model-agnostic framework that decomposes each prediction exactly into the own effect of each modality and one interaction term for every group of modalities, of any order, summarises these terms in interaction shares of every order, and then explains any chosen term at feature level.
The contributions of this paper are as follows:
\begin{itemize}
\item \textbf{Exact modality-level interaction detection.} Level~1 of our \ouralgo{} decomposes a multimodal prediction exactly into the own effect of each modality and interaction shares of \emph{every order} for every group of modalities, using the M\"obius transform of the modality game. We show that the pairwise score of InterSHAP is a closed-form summary of these terms that coincides with the exact interaction share when no interaction involves three or more modalities, and is biased otherwise.
\item \textbf{Hierarchical structure.} Beyond modality interactions, we define feature-level games whose attributions sum exactly to a chosen modality term, including each modality's participation in an interaction of any order and a matrix of cross-modal feature pairs, at a cost that grows with the terms explained rather than with the number of features.
\item \textbf{Empirical Validation.} We validate \ouralgo{} against exact ground truth on synthetic benchmarks with up to five modalities, and illustrate it on intensive care mortality and on breast cancer metastasis from Swedish health records with four modalities.
\end{itemize}

\section{Related Work}
\label{sec:related}
Post-hoc explanations of multimodal models differ in the level they explain, modalities or features, and in whether they separate what a modality contributes alone from what it contributes together with others.

\paragraph{Modality-level interaction scores} summarise in one score how much a model relies on cross-modal interactions.
EMAP measures the performance lost by the closest additive approximation of a model~\cite{hessel2020does}, thus needing labels.
SHAPE derives modality cooperation from unimodal and joint contributions~\cite{hu2022shape}, SRI separates synergy from redundancy through the geometry of SHAP vectors~\cite{ittner2021feature}, and PID estimates synergy in the data distribution~\cite{liang2023quantifying} rather than in the model.
InterSHAP~\cite{wenderoth2025measuring} applies the Shapley interaction index~\cite{grabisch1999axiomatic} to modalities and reports the share of model behaviour due to cross-modal interactions, globally and per sample, without labels; it has been adapted to survival models~\cite{swift2026quantifying}.
In settings with more than two modalities, it still only finds pairwise interactions, and the original publication could not show that it behaves as intended for synergy among three or four modalities~\cite{wenderoth2025measuring}.
These scores stop at pairs of modalities: none attributes an interaction to a group of three or more modalities, or to the features that produce it.

\paragraph{Feature-level attribution methods} are usually proposed for specific combinations of modalities: MM-SHAP sums the absolute Shapley values of image and text tokens per modality~\cite{parcalabescu2023mmshap}, which measures modality contributions but does not separate what modalities contribute alone from what they contribute together, and MultiSHAP estimates the interaction index of every image-patch and text-token pair by Monte Carlo sampling in one joint game~\cite{wang2025multishap}, so its cost grows with the number of features of both modalities, and its pair scores are not tied to any modality-level quantity.

\paragraph{Interaction indices} extend the Shapley value from single players to coalitions, and most derive from the M\"obius transform of a game (also called the Harsanyi dividends~\cite{harsanyi1963simplified}), which assigns one term to every coalition.
The Shapley interaction index~\cite{grabisch1999axiomatic}, the Shapley--Taylor index~\cite{sundararajan2020shapley}, Faith-SHAP~\cite{tsai2023faith}, and $n$-Shapley values~\cite{bordt2023shapley} differ in how they summarise the terms above a chosen order, and efficient estimators exist for flat feature games~\cite{muschalik2024shapiq}.
Owen values~\cite{owen1977values} divide the worth of a game at two levels, groups of players fixed in advance and the players within each group: each group receives its Shapley value in the game among groups, which its members then share, so an interaction between groups is split equally among them rather than reported as a term of its own. The dependence of explanations on how absent features are removed has been formalised in~\cite{covert2021explaining,fumagalli2025unifying}.
Apart from Owen values, these indices treat all features as one set of players, and none links a modality-level term to the features that produce it.

\bigskip\noindent In contrast to these lines of work, \ouralgo{} treats a multimodal prediction as one game seen at two resolutions, modalities and their features.
It decomposes the prediction exactly into the own effect of each modality and one interaction term for every group of modalities, of any order, and explains any chosen term at feature level, with every level summing exactly to the term above it and at a cost that grows with the terms explained.

\section{The \ouralgo{} Framework}

\subsection{Problem Formulation}
\label{sec:formulation}

Consider a machine learning classifier $f: \X \to [0,1]^{|\mathcal{Y}|}$, trained on a multimodal input space $\X \;:=\; \X_1 \times \cdots \times \X_M$ to infer labels in $\mathcal{Y}$. Each $\X_m$ denotes the input space of a single modality $m$, and let $\Mset := \{1, \dots, M\}$ denote the ordered set of all used modalities. Instances within $\X$ are denoted as the row vector $x = (x_1, \dots, x_M)$.

\paragraph{Players.}
The input of each modality is partitioned into a finite set of \emph{players}~$\Fm{m}$, which can be single features or meaningful groups of features (e.g., a one-hot block, a laboratory panel, a clinical note), and $\F := \Fm{1} \cup \dots \cup \Fm{M}$ is the disjoint union of all players.
For a coalition of players $\mathbb{A} \subseteq \F$, $\touch(\mathbb{A}) \;:=\; \{\, m : \mathbb{A} \cap \Fm{m} \neq \emptyset \,\}$
is the set of modalities that $\mathbb{A}$ touches, and $\Fm{\mathbb{S}} := \bigcup_{m \in \mathbb{S}} \Fm{m}$ the players of a set of modalities $\mathbb{S} \subseteq \Mset$.

\paragraph{Masking games.}
For $\mathbb{A} \subseteq \F$, $x_\mathbb{A}$ keeps the values of the players in $\mathbb{A}$ and replaces all others according to a masking distribution, e.g., a fixed reference value or random background rows.
The \emph{feature game} and the \emph{modality game} are 
\begin{equation}
w_x(\mathbb{A}) \;:=\; \mathbb{E}\big[f(x_\mathbb{A})\big], \quad \mathbb{A} \subseteq \F, \qquad\text{and}\qquad v_x(\mathbb{S}) \;:=\; w_x\big(\Fm{\mathbb{S}}\big), \quad \mathbb{S} \subseteq \Mset,
\label{eq:games}
\end{equation}
where the expectation is over the masking distribution.

\paragraph{Problem.}
\label{problem}
Given $f$, a masking distribution, and an instance $x$, decompose $v_x(\Mset) - v_x(\emptyset)$ exactly into the own effect of each modality and one interaction term for every group of two or more modalities, of any order; and, for any such term chosen by the user, attribute it to players of the modalities involved such that the attributions sum exactly to the term.

\subsection{\ouralgo{}}
\label{sec:method}

\begin{figure}[b]
    \centering
    \includegraphics[width=0.70\linewidth]{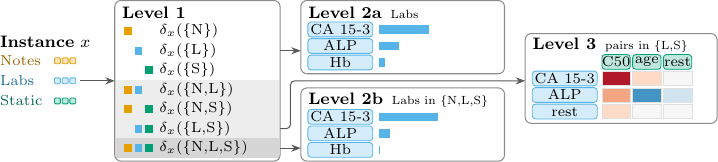}
    \caption{Overview of \ouralgo{} for one instance with three modalities (illustrative values). Level~1 decomposes the prediction into one term per group of modalities; coloured squares mark the modalities in each term and the shading its order (white: own effects; light grey: order~2; dark grey: order~3). A selected term is then explained at feature level: Level~2a gives the total effect of one modality (own effect and interactions), Level~2b its participation in an interaction of any order, and Level~3 the cross-modal player pairs of a pairwise term, with one ``rest'' player per modality.}
    \label{fig:hierarchical}
\end{figure}

To solve this problem, we propose \ouralgo{}, a three-level hierarchical framework for feature-interaction detection: \emph{Level~1.} detects modality vs. modality, \emph{Level~2.} modality vs. feature(-group), and \emph{Level~3.} feature(-group) vs. feature(-group) interactions. A conceptual overview is shown in Figure~\ref{fig:hierarchical}.

\subsubsection{Level 1: Any-Order Modality Decomposition.}
\label{sec:level1}
The \emph{modality terms}~$\delta_x(\mathbb{T})$ of $x$ are the M\"obius transform, or Harsanyi dividends, of the modality game (Figure~\ref{fig:hierarchical}, left) \cite{harsanyi1963simplified}:
\begin{equation}
\delta_x(\mathbb{T}) \;:=\; \sum_{\mathbb{S} \subseteq \mathbb{T}} (-1)^{|T| - |\mathbb{S}|}\, v_x(\mathbb{S}), \qquad \mathbb{T} \subseteq \Mset,\,|\mathbb{T}| > 0.
\label{eq:moebius}
\end{equation}
By M\"obius inversion, $v_x(\mathbb{S}) = v_x(\emptyset) + \sum_{\emptyset \neq \mathbb{T} \subseteq \mathbb{S}} \delta_x(\mathbb{T})$ for every $\mathbb{S}$; in particular, the terms sum exactly to $v_x(\Mset) - v_x(\emptyset)$.
A term with $|\mathbb{T}| = 1$ is the \emph{own effect} of a modality; a term with $|\mathbb{T}| \geq 2$ is a \emph{cross-modal interaction of order $|\mathbb{T}|$}: the part of the output that the modalities in $\mathbb{T}$ produce together and that no subset of them produces alone.

Over $N$ instances, let $\bar{\delta}(\mathbb{T}) := \frac{1}{N}\sum_x \delta_x(\mathbb{T})$ and $\overline{|\delta|}(\mathbb{T}) := \frac{1}{N}\sum_x |\delta_x(\mathbb{T})|$.
We compute two variants of \emph{global}~(i.e. instance-independent) modality interactions:
\begin{equation}
\ouralgo^{\text{net}} := \frac{\sum_{|\mathbb{T}|\geq 2} |\bar{\delta}(\mathbb{T})|}{\sum_{\mathbb{T} \neq \emptyset} |\bar{\delta}(\mathbb{T})|}, \quad
\ouralgo^{\text{mag}} := \frac{\sum_{|\mathbb{T}|\geq 2} \overline{|\delta|}(\mathbb{T})}{\sum_{\mathbb{T} \neq \emptyset} \overline{|\delta|}(\mathbb{T})}.
\label{eq:shares}
\end{equation}
The \emph{net} share $\ouralgo^{\text{net}}$ measures the systematic effect on the average output, so terms of opposite sign cancel across instances (as in InterSHAP~\cite{wenderoth2025measuring}), while the \emph{magnitude} share $\ouralgo^{\text{mag}}$ measures how large interactions typically are in individual predictions (as in SHAP~\cite{lundberg2017unified}).
A \emph{local} share describing a single instance $x$, can be computed as:
\begin{equation}
    \ouralgo_x := \frac{\sum_{|\mathbb{T}|\geq 2} |\delta_x(\mathbb{T})|}{\sum_{\mathbb{T} \neq \emptyset} |\delta_x(\mathbb{T})|}.
\end{equation}
Restricting the numerator to $|\mathbb{T}| = k$ gives the \emph{order share} $\rho_k$.

\subsubsection{Levels 2--3: Hierarchical structure}
\label{sec:hierarchy}

The lower levels explain a chosen modality term in terms of features or groups of features (Figure~\ref{fig:hierarchical}, right). Let $d_x(\mathbb{A})$, $\mathbb{A} \subseteq \F$, denote the M\"obius transform of the feature game $w_x$.
Since $v_x$ is $w_x$ restricted to coalitions of whole modalities (Eq.~\eqref{eq:games}) and the M\"obius transform is unique, each modality term is the sum of the player-level terms that touch exactly its modalities: 
\begin{equation}
    \delta_x(\mathbb{T}) \;=\; \sum_{\mathbb{A} \subseteq \F:\; \touch(\mathbb{A}) = \mathbb{T}} d_x(\mathbb{A}).
\label{eq:consistency}
\end{equation}

\begin{table}[tb]
    \centering
    \caption{The levels of \ouralgo{}. Each level is a game whose Shapley values (Level~3: matrix entries) sum exactly to the quantity in the second column.}
    \label{tab:levels}
    \small
    \setlength{\tabcolsep}{20pt}
    \resizebox{\textwidth}{!}{
    \begin{tabular}{lll}
    \toprule
    Level & Question & Sums exactly to \\
    \midrule
    1 & Which groups of modalities matter? & $v_x(\Mset) - v_x(\emptyset)$ \\
    2a & Which players of $m$ matter, with interactions? & $\sum_{\mathbb{T} \ni m}\delta_x(\mathbb{T})$ \\
    2b & Which players of $m$ take part in interaction $\mathbb{T}$? & $\delta_x(\mathbb{T})$ \\
    3 & Which cross-modal pairs produce $\mathbb{T} = \{a,b\}$? & $\delta_x(\mathbb{T})$ \\
    \bottomrule
    \end{tabular}}
\end{table}

\paragraph{Level 2.}
Level~2 covers games over players of one or two modalities for which Shapley values sum to a Level~1 quantity (Table~\ref{tab:levels}).
\underline{Level 2a} explains $w_x$ over the players of $m$ with the other modalities present, so its values sum to the own effect of $m$ plus all interactions involving $m$.
\underline{Level 2b} explains participation of features in $m$ with all other modalities in interactions of any order.
For a term $\mathbb{T}$ with $|\mathbb{T}| \geq 2$ and a modality $m \in \mathbb{T}$, let $R := \mathbb{T} \setminus \{m\}$ and define, for $\mathbb{A} \subseteq \Fm{m}$,
\begin{equation}
g^{\mathbb{T},m}_x(\mathbb{A}) \;:=\; \sum_{U \subseteq R} (-1)^{|R| - |U|}\; w_x\big(\mathbb{A} \cup \Fm{U}\big),
\label{eq:level2b}
\end{equation}
where the modalities outside $\mathbb{T}$ remain masked.
Each player-level term inside the interaction is split equally among the players of $m$ it contains, which gives the ``share of modality $m$'' in an interaction of any order a precise meaning.

\paragraph{Level 3.}
Level~3 explains cross-modal player pairs. For a pairwise term $\mathbb{T} = \{a, b\}$, we select players $P^a \subseteq \Fm{a}$ and $P^b \subseteq \Fm{b}$, e.g., those covering a fixed fraction of the absolute Level-2b mass, and merge the remaining players of each modality into one ``rest'' player.
On this reduced game, with the modalities outside $\mathbb{T}$ masked, we define the interaction matrix
\begin{equation}
I_{ij} \;:=\; \sum_{\mathbb{A} \ni i, j:\; \touch(\mathbb{A}) = \mathbb{T}} \frac{d_x(\mathbb{A})}{|\mathbb{A} \cap \Fm{a}|\cdot|\mathbb{A} \cap \Fm{b}|}, \qquad i \in P^a \cup \{r^a\},\; j \in P^b \cup \{r^b\},
\label{eq:level3}
\end{equation}
where $r^a, r^b$ are the rest players and, with slight abuse of notation, $d_x$ and $\touch$ refer to the reduced game.
By Eq.~\ref{eq:consistency}, $\sum_{i,j} I_{ij} = \delta_x(\mathbb{T})$, and each row sum $\sum_j I_{ij}$ equals the Level-2b value of $i$ in the reduced game.
The selection may be approximate (e.g., KernelSHAP~\cite{lundberg2017unified}) without affecting exactness, and the rest cells show how much of the interaction the selected players miss.

\subsubsection{Relation to InterSHAP.}
InterSHAP~\cite{wenderoth2025measuring} builds an $M \times M$ matrix from the pairwise Shapley interaction index (SII)~\cite{grabisch1999axiomatic}: off-diagonal entries are $\phi_{ij} := \mathrm{SII}_{ij}/2$, diagonal entries are $\phi_{ii} := \phi_i - \sum_{j \neq i}\phi_{ij}$ with $\phi_i$ the Shapley value of modality $i$, and the global score is $\sum_{i \neq j}\Phi_{ij} / \sum_{i,j}\Phi_{ij}$ with $\Phi_{ij} := |\frac{1}{N}\sum_x \phi_{ij}|$.

\begin{proposition}
\label{prop:intershap}
For every instance, $\phi_{ij} = \sum_{\mathbb{T} \supseteq \{i,j\}} \frac{\delta_x(\mathbb{T})}{2(|\mathbb{T}|-1)}$ for $i \neq j$, and $\phi_{ii} = \delta_x(\{i\}) + \sum_{\mathbb{T} \ni i,\, |\mathbb{T}| \geq 2} \big(\frac{1}{|\mathbb{T}|} - \frac{1}{2}\big)\, \delta_x(\mathbb{T})$.
Hence an interaction term of order $t \geq 2$ contributes $\frac{t}{2}\,\delta_x(\mathbb{T})$ to the off-diagonal entries in total and $(1 - \frac{t}{2})\,\delta_x(\mathbb{T})$ to the diagonal, which is zero for $t = 2$ and of opposite sign for $t \geq 3$.
\end{proposition}
\begin{proof}
Substitute $\mathrm{SII}_{ij} = \sum_{\mathbb{T} \supseteq \{i,j\}} \delta_x(\mathbb{T})/(|\mathbb{T}|-1)$~\cite{grabisch1999axiomatic}; the diagonal follows because each row sums to $\phi_i = \sum_{\mathbb{T} \ni i}\delta_x(\mathbb{T})/|\mathbb{T}|$~\cite{harsanyi1963simplified}.\qed
\end{proof}
Consequently, InterSHAP equals $\ouralgo^{\text{net}}$ when no interaction of order three or more is present.
Otherwise, it is biased in both directions: a pure order-$k$ interaction scores $\frac{k}{2(k-1)}$ instead of $1$ (i.e., $3/4$, $2/3$, and $5/8$ for $k=3,4,5$, respectively), and the negative diagonal mass of higher-order terms offsets own effects in the denominator, so InterSHAP can also exceed the true share.
The same holds per instance for local InterSHAP~\cite{wenderoth2025measuring} and $\ouralgo_x$; \ouralgo{} computes both scores from the same $2^M$ coalition values.

\subsubsection{Cost.}
Instead of $2^{|\F|}$ evaluations for the full feature game, \ouralgo{} needs $2^M$ for Level~1, one Shapley computation over $\Fm{m}$ per explained effect ($2^{|\mathbb{T}|-1}$ times more for an interaction), and $2^P$ per Level-3 matrix: the cost grows with the terms explained, not with the number of players.

\section{Experimental Setup}
\label{sec:experiments}

We verify \ouralgo{} against InterSHAP~\cite{wenderoth2025measuring}, SHAPE~\cite{hu2022shape}, SRI~\cite{ittner2021feature}, and EMAP~\cite{hessel2020does}~(generalised to $M$ modalities). All our experiments are performed on an AMD~EPYC~7513 CPU (32 cores, 503GB RAM) and 8 NVIDIA RTX A5500 GPUs (24GB VRAM each). The code for the experiments is publicly available on \href{https://github.com/FoxtrotRomeo/multimodal_SHAP}{GitHub}.


\paragraph{Datasets.}
In our experiments, we use three classification datasets: a synthetic benchmark as well as two, more realistic, clinical datasets.
\underline{(i)~Synthetic benchmark:}
First, we use a synthetic benchmark with known feature interactions.
For \emph{Level~1} experiments, each sample is described by one or two Boolean values per modality, and its label is a Boolean function of these bools.
The features are noisy random projections of these values (100 features per value, centered at $\mu = \pm 0.35$ with standard deviation~2), giving 100--200 features per modality.
We consider the following label functions: parity over $k$ modalities, \texttt{AND}, \emph{exactly one} of $k$ bools (the synergy task of InterSHAP), additive labels; redundancy, and uniqueness (as negative controls).
We vary the number of informative modalities $k \in \{2, \dots, 5\}$, either with $M = k$ modalities in total or with $M = 5$, where the remaining $5 - k$ modalities contain only noise.
In total, this yields 50 datasets of 20{,}000 samples each. We use $3{,}000$ samples per dataset as a test set.

For \emph{Levels~2 and 3}, we use $M=3$ modalities consisting of 10--12 Boolean features each. We plant sparse multilinear models, explained directly, for which feature-level M\"obius terms, and hence every level, are known in closed form: own effects, within- and cross-modal pairs, three-way terms, and a decoy with a large own effect but a weak cross-modal term. We draw 20 models and create 32 samples each; for KernelSHAP, we use 100 and 200 features per modality, where the closed forms still hold but enumeration is infeasible.
\underline{(ii)~Sepsis Cohort:}
Second, we use the \emph{sepsis} cohort, defined in~\cite{mondrejevski2024masicu}.
It comprises 2{,}606 intensive care stays from MIMIC-III~\cite{johnson2016mimic} with 194 deaths (7.4\%).
It has 53 static features and 47 time series over the first 24 hours at hourly resolution, grouped for exact enumeration into 13 static and 12 organ-system groups.
\underline{(iii)~Cancer Cohort:}
Third, the \emph{breast cancer} cohort, defined in~\cite{rugolon2026multimodal}, comprises 743 patients from Swedish health records, 281 (37.8\%) of whom develop metastasis within 180 days.\footnote{Approved by the Regional Ethical Review Board in Stockholm, permission no. 2014/1882-31/5.}
It has four modalities: 456 static features, medications (7 periods $\times$ 134 drugs), laboratory tests (6 periods $\times$ 207 tests), and up to 20 clinical notes per patient.

\paragraph{Protocol.}
For the \underline{synthetic data}, we base our experiments on \emph{oracle} classifiers (i.e. the functions used to generate the labels): As exact feature interactions are known, we can directly use them as ground truth.
Additionally, we train early, intermediate, and multi-head fusion networks, as well as late fusion with additive logits, early-fusion XGBoost, and a per-modality XGBoost model with averaged probabilities (no interaction by construction)\footnote{Learning rate $10^{-3}$, weight decay $10^{-2}$, best validation checkpoint, no tuning.}.
To validate Levels~2 and 3, we compare every level with its ground truth, exactly and with KernelSHAP~\cite{lundberg2017unified} ($10^3$ to $2 \times 10^5$ coalitions), from whose rankings we also select the Level-3 players.
Masking on synthetic data is done using the fixed value of $\mu$ (Level~1) or $0.5$ (Levels~2 and 3).

For the \underline{clinical data}, we reuse the classifiers from the original publications:
For sepsis, we retrain early fusion (attention and GRU encoder), intermediate fusion, late fusion averaging the probabilities of two branches (a negative control), and XGBoost on each of the five original folds. For this cohort, Level~3 keeps the ten groups with the largest mean absolute Level-2b value per fold.
For breast cancer, we explain the original intermediate-fusion model of each of the five outer splits~\cite{rugolon2026multimodal} and then present the mean. On the notes, we also compare the Level-2a values of KernelSHAP (five seeds, $10^3$ to $10^6$ coalitions) with exact enumeration.
Clinical data are masked at the training-fold mean, and masked notes are replaced by \texttt{[MASK]} tokens.
All clinical models are well above the no-skill AUPRC (Table~\ref{tab:clinical}).
\begin{table}[tb]
\centering
\caption{Clinical models: test performance and \ouralgo{} (magnitude and net aggregation), mean $\pm$ standard deviation over five folds (sepsis) or outer splits (breast cancer). AUROC and AUPRC are higher-is-better, Brier lower-is-better. No-skill AUPRC (prevalence): 0.074 (sepsis) and 0.378 (breast cancer); no-skill Brier: 0.069 and 0.235. Sepsis is explained on the probability of death, breast cancer on the logit scale.}

\label{tab:clinical}
\setlength{\tabcolsep}{7pt}
\resizebox{\textwidth}{!}{
\begin{tabular}{llccccc}
\toprule
Data & Model & AUROC & AUPRC & Brier & \ouralgo, mag & \ouralgo, net \\
\midrule
\multirow{4}{*}{Sepsis} & Early fusion & 0.858 $\pm$ 0.034 & 0.543 $\pm$ 0.103 & 0.064 $\pm$ 0.015 & 0.406 $\pm$ 0.138 & 0.202 $\pm$ 0.209 \\
 & Intermediate fusion & 0.889 $\pm$ 0.035 & 0.623 $\pm$ 0.089 & 0.057 $\pm$ 0.009 & 0.277 $\pm$ 0.102 & 0.130 $\pm$ 0.105 \\
 & Late fusion$^{a}$ & 0.883 $\pm$ 0.041 & 0.595 $\pm$ 0.105 & 0.077 $\pm$ 0.024 & 0.000 $\pm$ 0.000 & 0.000 $\pm$ 0.000 \\
 & XGBoost & 0.933 $\pm$ 0.029 & 0.716 $\pm$ 0.096 & 0.042 $\pm$ 0.011 & 0.251 $\pm$ 0.033 & 0.165 $\pm$ 0.114 \\
\midrule
Cancer & Intermediate fusion & 0.881 $\pm$ 0.033 & 0.831 $\pm$ 0.019 & 0.168 $\pm$ 0.014 & 0.109 $\pm$ 0.042 & 0.086 $\pm$ 0.046 \\
\bottomrule
\end{tabular}}
\\[2pt]\begin{minipage}{\textwidth}\scriptsize
$^{a}$Averages the probabilities of two independently trained branches, so its interaction is zero by construction (negative control).
\end{minipage}
\end{table}

Synthetic models are explained on the probability of the predicted class, as in InterSHAP, sepsis models on the probability of death, and the breast cancer models on the logit of metastasis, since their probabilities are saturated.
\section{Results}
\label{sec:results}

We report each property first on the oracles and planted models, where the ground truth is known, and then on the clinical models.
Additivity holds 
in every setting: the Level-1 terms sum to the prediction to within $10^{-13}$ on both clinical cohorts, and every lower level matches its ground truth 
on the planted models (Table~\ref{tab:planted}).

\subsection{Interactions Beyond Pairs}
\label{sec:res_anyorder}
We test Level~1 on oracles with known interactions and on a trained model with four modalities.
\begin{table}[tb]
\centering
\caption{Interaction scores of the oracles (3{,}000 test rows; $M{=}5$, $M{=}4$ for AND and exactly-one), for the predicted class. ``Expected'' is the share that holds by construction (-- where it depends on the decomposition). Higher is more interaction; EMAP gap (accuracy difference) and SHAPE (signed ratio) are on other scales.}
\label{tab:oracle}
\setlength{\tabcolsep}{7pt}
\resizebox{\textwidth}{!}{
\begin{tabular}{lccccccc}
\toprule
Label Function & Expected & InterSHAP & \ouralgo$^\text{net}$ & \ouralgo$^\text{mag}$ & SHAPE$^{b}$ & SRI & EMAP gap \\
\midrule
Additive, redundancy, uniqueness$^{c}$ & 0 & 0.000 & 0.000 & 0.000 & 0.000 & 0.000 & 0.000 \\
\midrule
Parity, $k{=}2$ & 1 & 1.000 & 1.000 & 1.000 & 1.000 & 0.250 & 0.469 \\
Parity, $k{=}3$ & 1 & 0.750 & 1.000 & 1.000 & 1.000 & 0.500 & 0.619 \\
Parity, $k{=}4$ & 1 & 0.667 & 1.000 & 1.000 & 1.000 & 0.750 & 0.491 \\
Parity, $k{=}5$ & 1 & 0.625 & 1.000 & 1.000 & 1.000 & 1.000 & 0.473 \\
Nested mixture, orders 2--5 & 1 & 0.698 & 1.000 & 1.000 & 1.000 & 0.678 & 0.204 \\
Order 1 + order 3 & 0.5$^{a}$ & 0.522 & 0.534 & 0.500 & 0.534 & 0.375 & 0.004 \\
\midrule
AND, $k{=}4$ & -- & 0.951 & 0.744 & 0.733 & 0.744 & 0.242 & 0.061 \\
Exactly one, $k{=}4$ & -- & 0.880 & 0.662 & 0.600 & 0.662 & 0.420 & 0.041 \\
\bottomrule
\end{tabular}}
\\[2pt]\begin{minipage}{\textwidth}\scriptsize
$^{a}$Magnitude share; the net share depends on how the signs of the two parities average out. $^{b}$Game-based variant. $^{c}$All scores are $0.000$ on each of the three settings.
\end{minipage}
\end{table}

\noindent\textbf{Oracles.}
On pure parities, where all behaviour is interaction by construction, \ouralgo{} is $1.000$ for every order, whereas InterSHAP falls to $0.750$, $0.667$, and $0.625$ for $k = 3, 4, 5$, as Proposition~\ref{prop:intershap} predicts; on \texttt{AND} of four modalities it exceeds \ouralgo{} instead ($0.951$ against $0.744$; Table~\ref{tab:oracle}).
SRI and the EMAP gap do not separate interaction strength from order, and SHAPE equals the net \ouralgo{} score on every oracle,
but reports one total.
The order shares recover the structure: the nested mixture of parities of orders 2--5, with equal weights, has magnitude order shares $0.250$ each.

\smallskip\noindent\textbf{Higher orders on clinical data.}
On breast cancer, the only cohort with more than two modalities, interactions hold $0.109 \pm 0.042$ of the magnitude, with order shares of $0.096$, $0.012$, and $0.001$ for orders 2--4 (Figure~\ref{fig:breast}a), so InterSHAP and \ouralgo{} agree globally (net $0.082$ against $0.086$).
Per patient, however, InterSHAP is lower for $93.0\%$ of them, and for half of all patients
more than a tenth of the interaction mass involves three or four modalities; the largest such term, static $\times$ laboratory $\times$ notes, is larger than four of the six pairwise terms.

\subsection{Hierarchical Structure}
\label{sec:res_hierarchy}

\begin{table}[tb]
\centering
\caption{Levels~2 and~3 on the 20 planted models against their ground truth (closed form; true values up to $0.144$). Exact: largest absolute error of \ouralgo{} with exact enumeration. KernelSHAP: 90th percentile of the relative $L_2$ error (lower-is-better) and ranking agreement, the share of the features covering 90\% of the true values that are ranked on top (Level~3: recall of the planted pairs; higher-is-better), at $10^3$ and $2 \times 10^5$ coalitions with 100 features per modality.}
\label{tab:planted}
\setlength{\tabcolsep}{15pt}
\resizebox{\textwidth}{!}{
\begin{tabular}{llccccc}
\toprule
& & & \multicolumn{2}{c}{KernelSHAP error} & \multicolumn{2}{c}{Ranking agreement} \\
\cmidrule(lr){4-5}\cmidrule(lr){6-7}
Level & Explains & Exact error & $10^3$ & $2 \times 10^5$ & $10^3$ & $2 \times 10^5$ \\
\midrule
2a & Total effect & $4.4 \times 10^{-14}$ & 0.041 & 0.002 & 0.999 & 1.000 \\
2b & Pairwise term & $6.7 \times 10^{-15}$ & 0.049 & 0.003 & 1.000 & 1.000 \\
2b & Three-way term & $3.3 \times 10^{-15}$ & 0.044 & 0.002 & 1.000 & 1.000 \\
3 & Pair matrix & $1.2 \times 10^{-16}$ & \multicolumn{2}{c}{exact} & 1.000 & 1.000 \\
\bottomrule
\end{tabular}}
\end{table}

\begin{figure}[tb]
    \centering
    \includegraphics[width=0.70\linewidth]{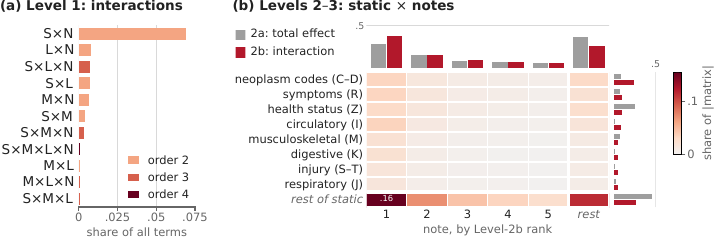}
    \caption{\ouralgo{} on breast cancer averaged over the five outer splits. (a)~Level~1: interaction terms as shares of the summed mean absolute terms (S: static, M: medications, L: laboratory, N: notes); the own effects hold the remaining $0.891$. (b)~Levels~2--3 of the static $\times$ notes term for the 631 patients for whom it is the strongest pairwise interaction of the notes. Bars: share of each note and static group in the total effect of its modality (Level~2a; grey) and in the interaction (Level~2b; red).}
\label{fig:breast}
\end{figure}

\smallskip\noindent\textbf{Recovery of planted interactions.}
With exact enumeration, every level matches its ground truth to within $4.4 \times 10^{-14}$, whereas the smallest nonzero true value is $9.6 \times 10^{-6}$ (Table~\ref{tab:planted}): every planted interaction is recovered on exactly its features and with its true value, while noise features, within-modality pairs at Levels~2b and~3, and Level-3 cells that no planted term reaches receive nothing.

\smallskip\noindent\textbf{Approximate selection.}
KernelSHAP rankings suffice to select the Level-3 players: on the planted models, KernelSHAP ranks on top at least $99.9\%$ of the features that carry $90\%$ of each true explanation at every budget, every planted cross-modal pair is selected, and the matrix is exact for any selection (Table~\ref{tab:planted}).
On the breast cancer notes (267 patients with 20 notes), KernelSHAP is about 100 times faster than exact enumeration at $10^3$ coalitions but has a median relative $L_2$ error of $0.184$; reaching $0.008$ takes $10^5$ coalitions, where it is only ten times faster.

\smallskip\noindent\textbf{Total effect and interaction.}
The players that matter most for a modality need not be those that interact with another, and Levels~2a and~2b separate the two: on the planted models, the decoy, with a large own effect and a weak cross-modal term, ranks first at Level~2a but only third at Level~2b, as in the ground truth.
The breast cancer model shows the same pattern (Figure~\ref{fig:breast}b): health-status codes (ICD-10 Z) carry $0.253$ of the static total effect but only $0.098$ of the static $\times$ notes interaction, whereas the neoplasm codes rise from $0.086$ to $0.239$; on the notes side, the note with the largest Level-2b value carries $0.375$ of the interaction, against $0.283$ of the total effect.

\smallskip\noindent\textbf{Concentration of an interaction.}
The rest cells of Level~3 show how much of an interaction the selected players miss: on the planted models they hold $0.048$ of the matrix on the decoy's term, whose weak pair is not selected even from the exact values, and none on the other terms.
Models with similar Level-1 shares can therefore differ at feature level.
On sepsis, XGBoost and intermediate fusion have similar interaction shares ($0.251$ and $0.277$; Table~\ref{tab:clinical}), but Level~2b locates the static $\times$ time-series interaction of XGBoost in two static groups, GCS ($0.589$) and ventilation status ($0.332$), whereas the neural models spread it more evenly, with no static group above $0.164$.
At Level~3, with ten groups selected per fold, the rest cells hold $0.126 \pm 0.052$ of the mean absolute matrix for XGBoost, whose largest pairs, GCS with acid--base/perfusion, haemodynamics, and renal function, are selected in all five folds, against $0.422 \pm 0.038$ and $0.441 \pm 0.058$ for early and intermediate fusion.

\subsection{Sensitivity of Interaction Scores}
\label{sec:res_semantics}

The shares depend on the aggregation and the masking (Section~\ref{sec:res_anyorder}).
The net aggregation lets terms of opposite sign cancel: on the oracle mixture of an order-1 and an order-3 parity explained for class~1, the net share is $0.208$ where the magnitude share is $0.500$.
On trained models it is also unstable: across the folds of early-fusion sepsis it ranges from $0.001$ to $0.451$, and pooling the signed terms of the five breast cancer models lowers it from $0.086$ to $0.028$ (magnitude: $0.109$ to $0.095$).
The output scale matters by construction: late fusion that adds per-modality logits has no interaction on the logit scale, yet reaches a net share of $0.442$ on the probability scale.
Trained models cannot serve as ground truth for any of these effects: their net shares correlate with the oracles' across the 50 datasets ($r$ from $0.567$ to $0.738$; $0.182$ for logit-additive late fusion), and the averaged per-modality XGBoost models, which cannot interact, score below $10^{-4}$ under InterSHAP, SHAPE, and both \ouralgo{} shares, but on the seven additive datasets the other trained models show net shares of $0.065$--$0.504$.

\section{Discussion and Conclusion}
\label{sec:discussion}

We presented \ouralgo{}, which decomposes each prediction of a multimodal model exactly into the own effects of its modalities and their interactions of every order, and explains any chosen term at feature level with attributions that sum exactly to it.

We showed that pairwise InterSHAP~\cite{wenderoth2025measuring} is a lossy summary of this decomposition: it underestimates pure higher-order interactions, overestimates others, and is exact only when no group of three or more modalities interacts.
Where interactions are small, as InterSHAP found for glioma survival~\cite{swift2026quantifying} and both scores find globally on breast cancer, the two agree, but the per-instance order shares of \ouralgo{} show where a pairwise score does not suffice.

MM-SHAP~\cite{parcalabescu2023mmshap} and MultiSHAP~\cite{wang2025multishap} attribute to features or feature pairs in one flat game, without tying the attributions to a modality-level term.
In \ouralgo{}, every feature-level attribution is part of a named own effect or interaction, recovered exactly on planted models, which separates the players that matter for a modality from those that carry an interaction, and shows how concentrated an interaction is: on sepsis, for example, models with similar interaction shares can rely on few or on many feature pairs.

InterSHAP uses the net aggregation to avoid inflation by effects that cancel across a dataset~\cite{wenderoth2025measuring}, but the net share varied by more than two orders of magnitude between the folds of one architecture, and logit-additive late fusion interacts on the probability scale only.
We recommend the magnitude share as the primary summary, computed per model before averaging, and stating the masking, the output scale, and the explained class with any interaction score.

Nevertheless, \ouralgo{} is explicitly subject to limitations: Level~1 costs $2^M$ evaluations per instance, affordable for five or fewer modalities but not for many more, and Level~3 covers pairwise terms only.
All results depend on the masking by design, and the sepsis feature groups were not reviewed by a clinician.
Future work therefore may include conditional masking and order caps for many modalities.

\bibliographystyle{splncs04}
\bibliography{refs}

\end{document}